%% file: Xu.tex
\documentclass[letterpaper]{article} 
\usepackage{aaai2027}  
\usepackage[hyphens]{url}  
\usepackage{graphicx} 
\usepackage{natbib}  
\usepackage{caption} 
\DeclareCaptionStyle{ruled}{labelfont=normalfont,labelsep=colon,strut=off} 
\usepackage{booktabs}
\usepackage{amsmath}
\usepackage{amssymb}
\usepackage{multirow}
\usepackage{array}
\newcommand{\method}{In-JEPA}

\title{Inertial-JEPA: Efficient Object-Centric World Modeling\\Based on Inertial Residuals}
\author{
    Tianchi Xu\textsuperscript{\rm 1,\rm 2},
    Yuanxin Zhong\textsuperscript{\rm 2}\corresponding,
    Wenbo Zhao\textsuperscript{\rm 1},
    Zhecheng Wang\textsuperscript{\rm 1}\corresponding
}
\affiliations{
    \textsuperscript{\rm 1}College of Urban and Environmental Sciences, Peking University\qquad\textsuperscript{\rm 2}RIMBOT\\
    tianchixu@stu.pku.edu.cn, jacob@rimbot.com, zhaowenbo26@stu.pku.edu.cn, zhecheng@pku.edu.cn
}

\makeatletter
\let\aaai@maketitle@without@teaser\@maketitle
\def\@maketitle{%
  \aaai@maketitle@without@teaser
  \begingroup
    \centering
    \includegraphics[width=\textwidth]{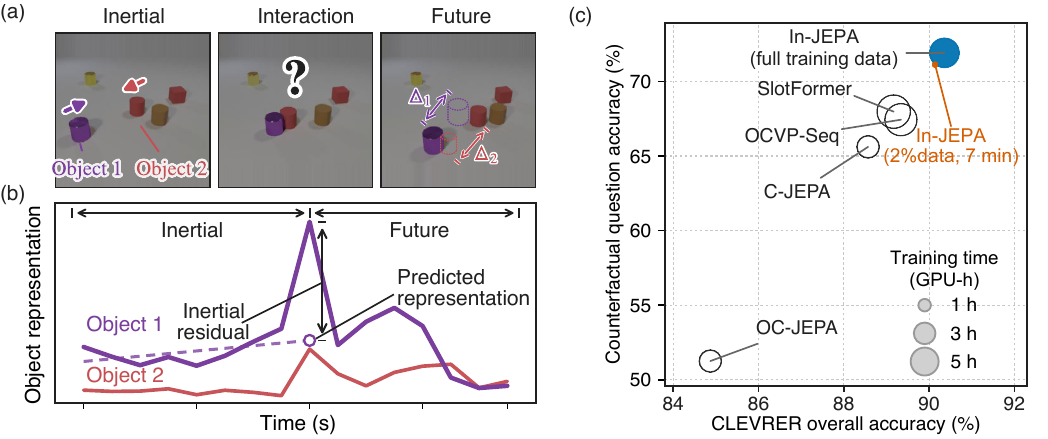}\par
    \captionof{figure}{Inertial residual modeling and training efficiency. \textbf{(a)} Interaction-aware data sampling retains histories in which object motion changes. \textbf{(b)} The inertial residual measures the deviation between the latest object representation and its counterfactual inertial continuation. \textbf{(c)} Training time is measured over 30 world-model epochs after shared slot extraction. In-JEPA uses $\sim$2\% of the CLEVRER world-model training samples and 1.97\% of its full-data training time while matching or exceeding baselines.}%
    \label{fig:headline}%
    \par%
  \endgroup
}
\makeatother

\begin{document}

\maketitle

\begin{abstract}
Object-centric world models learn object-state transitions, but most do not explicitly model how interactions alter them. Routine motion dilutes rare interactions, making learning inefficient. To overcome these challenges, we introduce \textbf{Inertial-JEPA (In-JEPA)}, a physics-informed, interaction-aware joint-embedding predictive architecture (JEPA) with an inertial prior and a single future-state objective. Inspired by Newton's law of inertia, In-JEPA linearly extrapolates each latest object representation from earlier history and calculates the deviation from this counterfactual continuation, denoted as ``inertial residual''. An attention-based residual mixer further relates these residuals across objects to capture interactions. This mechanism enables efficient learning: interaction-aware data sampling focuses training on samples in which motion changes, while stochastic residual-token concatenation provides a random subset of additional cues without altering observed history. With approximately 2\% of CLEVRER training samples, In-JEPA matches or exceeds object-centric state of the art on CLEVRER reasoning and Push-T planning. On the more complex MOVi-C benchmark, its final-step rollout error is approximately 20\% lower than a comparable object-centric model, alongside consistent gains in scale-independent latent error and decoded foreground mIoU. These results show that inertial residuals provide an explicit inductive bias for efficiently learning object interactions.
\end{abstract}

\begin{links}
    \link{Code}{https://github.com/TianchiXu1/injepa}
\end{links}

\section{Introduction}

World models learn compact latent representations whose transitions can be used for prediction, reasoning, and planning \citep{ha2018worldmodels,hafner2019planet,hafner2025dreamerv3,xu2026nimcritic}. Joint-embedding predictive architectures (JEPAs) predict target representations in latent space rather than reconstructing every visual detail \citep{lecun2022path,bardes2024vjepa,assran2025vjepa2}, while object-centric encoders decompose a scene into object representations that can be tracked and updated separately \citep{locatello2020slot}. Together, these ideas provide a compositional basis for understanding how objects move, interact, and shape future scenes across extended horizons.

Despite this progress, learning physical interactions remains challenging. Masked predictive learning removes part of the visual or latent inputs so that prediction requires contextual information \citep{he2022mae,tong2022videomae,venkatesh2024cwm,nam2026cjepa}. Object-centric dynamics models represent relations through graphs, factorized attention, sparse interaction modules, or explicit kinematics \citep{kipf2020cswm,villar2023ocvp,lei2025spartan,song2025ock}. Physical and counterfactual reasoning methods introduce symbolic events, physical variables, or causal structure \citep{yi2020clevrer,li2022deconfounding,tang2023phycine,liu2023counterfactual}. These studies improve relational prediction, but samples in which interactions change motion remain sparse within datasets dominated by routine trajectories. Models may therefore devote most of their training budget to frequent routine motion rather than the rarer transitions needed for reasoning and planning.

Physical inertia provides a direct way to expose these changes. An object should continue its recent motion unless an interaction alters that motion. The deviation between its latest state and this counterfactual continuation, therefore, provides an explicit signal that its dynamics have changed. Relating concurrent deviations across objects turns local motion changes into interaction-aware information. This mechanism allows the model to allocate its limited training budget to informative transitions instead of treating routine motion and changes caused by interactions equally.

Based on this idea, we develop \textbf{Inertial-JEPA (In-JEPA)}, a physics-informed, interaction-aware object-centric world model. In-JEPA fits an inertial continuation from each object's earlier latent history, computes the deviation of its latest state, and mixes these residuals across objects. Interaction-aware data sampling focuses training on samples in which motion changes, while stochastic residual-token concatenation provides a random subset of additional cues without altering observed history. The predictor retains the standard future-state objective and uses observed history alone for lightweight CLEVRER and MOVi-C rollouts. In-JEPA matches or exceeds object-centric state of the art on CLEVRER reasoning and Push-T planning and improves late-horizon rollout quality on the more complex MOVi-C benchmark. By concentrating optimization on informative transitions, it achieves these results with substantially fewer training samples and shorter training time. Our major contributions are summarized as follows:
\begin{itemize}
    \item We introduce an inertial-residual mechanism that explicitly models interaction-induced deviations from inertial continuation without masking any observed history.
    \item The mechanism enables efficient learning by combining interaction-aware data sampling with stochastic residual conditioning, reducing the required training samples and time under a single future-state objective.
    \item In-JEPA matches or exceeds object-centric state of the art on CLEVRER reasoning and Push-T planning and improves late-horizon rollout stability and decoded foreground quality on the more complex MOVi-C benchmark.
\end{itemize}

\section{Related Work}

\noindent\textbf{Joint-embedding predictive architectures.}
Joint-embedding predictive architectures learn representations by predicting targets in latent space rather than reconstructing every visual detail \citep{lecun2022path,assran2023ijepa}. A target encoder provides the representation to be predicted, allowing the predictor to emphasize information shared across views or time. This paradigm has progressed from image representation learning to video understanding, prediction, and planning \citep{bardes2024vjepa,assran2025vjepa2}, while self-distilled visual features and large-scale multimodal visual benchmarks provide strong frozen targets and backbones \citep{oquab2024dinov2,wang2024skyscript}. A similar direction uses masked image or video reconstruction, with masks designed to emphasize informative motion and semantic content \citep{he2022mae,tong2022videomae}. In physical world models, masking can construct counterfactual prompts, remove object histories, or focus prediction on interacting objects \citep{venkatesh2024cwm,nam2026cjepa,paidi2026iajepa}. Although these approaches make contextual information necessary, their learning signal depends on what and how much information is hidden, and the physical change caused by an interaction remains implicit across long prediction horizons. Instead, In-JEPA preserves the complete observed history and uses departures from inertial continuation as an explicit interaction-aware training signal.

\noindent\textbf{Object-centric video dynamics.}
Object-centric learning first decomposes a scene into representations that can be discovered and tracked through slots, conditional updates, or temporal feature similarity \citep{locatello2020slot,kipf2022savi,seitzer2023dinosaur,zadaianchuk2023videosaur}. Building on these representations, a second line of research models object dynamics through relational graphs, autoregressive transformers, transitions within individual objects and across different objects, or sparse relations \citep{kipf2020cswm,lin2020gswm,wu2023slotformer,villar2023ocvp,jiang2024slotssm,lei2025spartan}. More recent research extends these models to relational manipulation, planning with latent actions, long-horizon progress modeling, modular interaction structure, and explicit kinematics \citep{mosbach2025sold,villarcorrales2025playslot,feng2025interactive,song2025ock,xu2026nimcritic}. This progression increases the capacity to exchange information across objects, but it does not determine which transitions dominate training. Under limited training budgets, frequent routine motion can overwhelm the sparse samples in which interactions change motion. In-JEPA addresses this gap by combining object-level relational exchange with an inertial prior and interaction-aware data sampling.

\noindent\textbf{Physics-informed and counterfactual reasoning.}
Physics-informed world models represent dynamics through object relations, structured physical states, or Newtonian latent transitions \citep{kossen2020stove,li2025slotpi,jaques2021newtonianvae}. Physical reasoning benchmarks and neural readers connect object trajectories to descriptive, predictive, explanatory, and counterfactual questions \citep{yi2020clevrer,ding2021aloe}. The Dynamic Concept Learner tracks objects over time and uses graph-based dynamics to ground physical events for video question answering \citep{chen2021dcl}. A complementary direction introduces latent confounders, intrinsic properties, structural interventions, or decomposed object-centric causality \citep{li2022deconfounding,tang2023phycine,liu2023counterfactual,zhang2026surdcrl}. These formulations provide useful physical or causal structure, but often require specialized variables, additional objectives, or domain-specific assumptions. In-JEPA makes a narrower physical commitment: Newtonian inertia defines a counterfactual continuation in latent space, and its deviation is used only as a conditioning cue without extra physical supervision, allowing the standard future-state \mbox{objective to remain unchanged.}

\section{In-JEPA}

\noindent\textbf{Problem setup and objective.}
An object-centric world model receives a sequence of object representations and predicts their future states. Most training samples contain smooth object motion, while only a small subset captures interactions that alter object motion. A standard future-prediction loss can therefore be dominated by routine transitions, although the rarer changes are particularly important for reasoning and planning. Our goal is to make these changes explicit, preserve the complete observed history, and retain a simple single-loss training objective. This separates the scene history needed for prediction from deviations that reveal changed object dynamics. Figure~\ref{fig:headline} summarizes the approach, and Supplementary Table~A1 defines the notation.
Each observed or future RGB frame $x_t$ is processed by the same frozen object-centric encoder $E$, which produces \mbox{$N$ slot representations:}
\begin{equation}
z_t=E(x_t)=
\left[z_t^1,\ldots,z_t^N\right]
\in\mathbb{R}^{N\times d},
\label{eq:slots}
\end{equation}
where $z_t^i\in\mathbb{R}^{d}$ denotes the representation of slot $i$, and $d$ is the slot dimension. Each training sample contains $H$ observed slot states $z_{0:H-1}$ followed by $T$ future targets $z_{H:H+T-1}$, with $H{=}6$, $3$, and $7$ on CLEVRER, Push-T, and MOVi-C, respectively. The world-model predictor $f_\theta$, with trainable parameters $\theta$, uses learned future queries to produce $\hat z_{H:H+T-1}$. Its future-state objective is
\begin{equation}
\mathcal{L}_{\mathrm{future}}
=
\frac{1}{TNd}
\sum_{\tau=H}^{H+T-1}
\big\lVert
\hat z_\tau-\mathrm{sg}(z_\tau)
\big\rVert_F^2,
\label{eq:future}
\end{equation}
where $\mathrm{sg}$ denotes ``stop gradients'' through targets from $E$, and $\lVert\cdot\rVert_F$ is the Frobenius norm. In-JEPA keeps the observed history intact, while the frozen encoder provides stable targets. Equation~\ref{eq:future} is the only optimization objective. The proposed mechanism changes the training input without introducing an auxiliary loss, keeping optimization straightforward and the future prediction target unchanged.

\noindent\textbf{Inertial residual.}
The future-state objective specifies what the model should predict, but it does not explicitly identify when an interaction has changed an object's motion. Estimating this change by extrapolating only the last two latent states can be sensitive to representation noise, even when visual motion is stable. We therefore linearly fit the earlier history while holding out the latest observed state. Using several earlier states makes the reference trend less sensitive to the noise of a single state's latent representation. The held-out state then provides a direct baseline to measure whether the recent motion continued.

For slot $i$, ordinary least squares (OLS) fits an intercept $b$ and latent trend $v$ to the first $H-1$ observations:
\begin{equation}
\begin{aligned}
(\hat b^i,\hat v^i)
&=
\arg\min_{b,v}
\sum_{t=0}^{H-2}
\left\lVert
z_t^i-(b+tv)
\right\rVert_2^2,\\
\tilde z_{H-1}^i
&=
\hat b^i+(H-1)\hat v^i,\\
r^i
&=
z_{H-1}^i-\tilde z_{H-1}^i.
\end{aligned}
\label{eq:residual}
\end{equation}
Inspired by Newton's law of inertia, we formally define $\tilde z_{H-1}^i$ as the \emph{counterfactual inertial continuation}, the representation expected if recent motion continued without a new interaction. The inertial residual $r^i$ is the deviation of the observed state from this continuation. A small residual indicates that the latest representation remains similar to its earlier trend, while a larger residual indicates that the motion deviates substantially from inertial continuation in latent space. This linear fit is robust to horizon length: varying the OLS fitting window from two to five frames shifts CLEVRER validation MSE by only 0.17\% (Supplementary Table~A6).

\begin{figure*}[t]
\centering
\includegraphics[width=\textwidth]{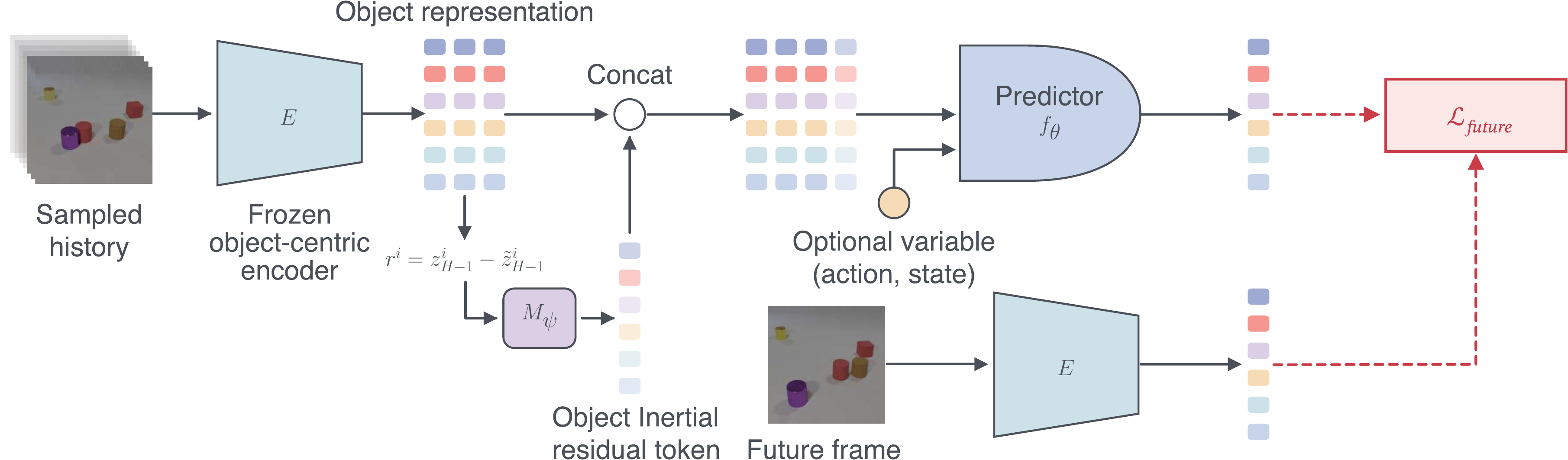}
\caption{In-JEPA training. A frozen encoder extracts object slots. The mixer shares deviations from each slot's linear continuation across objects. A random subset of mixed residual tokens is appended to the observed history before prediction.}
\label{fig:method}
\end{figure*}

Frozen latent dimensions can differ substantially in scale and may contain occasional outliers. We therefore normalize each residual using the training-set median $\mu_{\mathrm{med}}$ and median absolute deviation $\sigma_{\mathrm{mad}}$ \citep{rousseeuw1993mad}:
\begin{equation}
\bar r^i
=
\frac{r^i-\mu_{\mathrm{med}}}
{\sigma_{\mathrm{mad}}+\epsilon},
\label{eq:residual_normalization}
\end{equation}
where the operation is applied per latent dimension. The median and unscaled median absolute deviation pool all eligible slots over the training samples, are computed once, and are then fixed. We use $\epsilon{=}10^{-6}$ for both robust scaling and $u^i=\bar r^i/\max(\lVert\bar r^i\rVert_2,\epsilon)$, which is well-defined even when the residual is zero. Figure~\ref{fig:method} summarizes \mbox{the training framework.}

\noindent\textbf{Interaction-aware residual mixer.}
A residual from one slot alone is ambiguous because it may reflect not only an interaction but also representation noise, occlusion, or slot reordering. Changes occurring concurrently across several objects provide the relational context needed to distinguish a shared interaction from an isolated fluctuation. We therefore use an attention-based residual mixer $M_\psi$ with trainable parameters $\psi$ to exchange information across all $N$ residuals. Using scaled dot-product attention \citep{vaswani2017attention}, \mbox{it produces}
\begin{equation}
a^i=
\mathrm{softmax}\!\left(
\frac{
W_Q u^i
(W_Ku^{1:N})^\top
}{
\sqrt d
}
\right)
W_Vu^{1:N}
+p_{H-1},
\label{eq:mixer}
\end{equation}
where $u^{1:N}$ stacks the normalized residuals, $W_Q,W_K,W_V\in\mathbb{R}^{d\times d}$ are bias-free learnable linear projections, and $p_{H-1}$ is the temporal embedding of the latest observed state. The resulting token $a^i$ relates the deviation of slot $i$ to concurrent deviations across the scene, converting individual changes into an interaction-aware signal. Parameter-free and no-mixer variants are evaluated to separate the effect of relational exchange from \mbox{that of learned projections.}

\noindent\textbf{Stochastic residual conditioning.}
Concatenating every residual token would reveal the complete change signal and could introduce a shortcut during training. Instead, we define the maximum residual-token budget as $K$. For each training sample, $k$ is drawn uniformly from zero through $K$, and $k$ slot indices are selected without replacement. The corresponding tokens are concatenated with the complete observed history, and outputs at residual-token positions are discarded. Resampling $k$ per sample exposes the predictor to varying amounts of context while mitigating potential shortcuts. At $K{=}4$, training uses two residual tokens on average, and one fifth of the inputs contain only the observed history. When $k{=}0$, the training input matches history-only inference exactly. At inference, CLEVRER and MOVi-C rollouts use observed history alone ($k{=}0$), whereas action-conditioned Push-T planning retains the four history-derived residual tokens to aid action selection.

\noindent\textbf{Interaction-aware data sampling.}
Residual conditioning makes motion changes explicit, but efficient learning also requires emphasizing these sparse changes during training. Let $\mathcal D$ denote the complete set of training samples. The interaction-aware sampling rule constructs $\mathcal D_I\subset\mathcal D$ based on CLEVRER interaction metadata \citep{yi2020clevrer}. The annotated event is aligned with the latest observed state, and the entry check rejects a sample if an object first becomes visible during its prediction span. This benchmark-specific metadata defines the training curriculum but does not serve as a prediction target, classifier label, or auxiliary loss.

We also evaluate equal-size latent-change sampling, which ranks frozen-slot changes without metadata (Supplementary Figure~A2), and equal-size random sampling. The model trained on all samples in $\mathcal D$ retains the same residual mechanism and is denoted as \emph{In-JEPA (full data)}.

\noindent\textbf{Training.}
The object-centric encoder $E$ remains frozen. AdamW \citep{loshchilov2019adamw} optimizes the predictor parameters $\theta$ and, when used, the mixer parameters $\psi$ through Eq.~\ref{eq:future}. The inertial residual, residual mixer, and interaction-aware data sampling shape how the single future-state objective is optimized without altering \mbox{the prediction target.}

\begin{table*}[t]
\centering
\renewcommand{\arraystretch}{1.06}
\setlength{\tabcolsep}{1.6pt}
\begin{tabular*}{\textwidth}{@{\extracolsep{\fill}}lcccccccccc@{}}
\toprule
\multirow{2}{*}[-0.55ex]{Model}
& \multirow{2}{*}[-0.55ex]{$\lvert\mathcal{M}\rvert$}
& \multirow{2}{*}[-0.55ex]{%
    \begin{tabular}[c]{@{}c@{}}
    Training time\\
    (GPU-h) $\downarrow$
    \end{tabular}}
& \multirow{2}{*}[-0.55ex]{%
    \begin{tabular}[c]{@{}c@{}}
    Average per\\
    que. (\%) $\uparrow$
    \end{tabular}}
& \multicolumn{2}{c}{Counterfactual (\%) $\uparrow$}
& \multicolumn{2}{c}{Explanatory (\%) $\uparrow$}
& \multicolumn{2}{c}{Predictive (\%) $\uparrow$}
& \multirow{2}{*}[-0.55ex]{%
    \begin{tabular}[c]{@{}c@{}}
    Descriptive\\
    (\%) $\uparrow$
    \end{tabular}} \\
\cmidrule(lr){5-6}
\cmidrule(lr){7-8}
\cmidrule(lr){9-10}
& & & & per opt. & per que. & per opt. & per que. & per opt. & per que. & \\
\midrule
\multicolumn{11}{l}{\emph{SAVi encoder}}\\
\midrule
SlotFormer & -- & 7.12 & 83.13 & 83.25 & 56.06 & 94.25 & 84.73 & 87.09 & 77.05 & 87.87 \\
OCVP-Seq & -- & 6.83 & 82.42 & 81.75 & 52.73 & 93.89 & 83.65 & 85.42 & 73.58 & 87.85 \\
OC-JEPA & 0 & 3.18 & 81.85 & 80.15 & 49.26 & 93.57 & 82.93 & 86.65 & 75.82 & 87.60 \\
C-JEPA & 2 & 3.23 & 83.47 & 84.73 & 59.20 & 94.74 & 85.81 & 86.65 & 76.19 & 87.70 \\
In-JEPA (full data) & -- & 5.69 & 83.90 & 84.98 & 59.50 & 94.90 & 86.44 & \textbf{87.79} & \textbf{77.72} & 88.06 \\
In-JEPA & -- & \textbf{0.14} & \textbf{83.96} & \textbf{85.34} & \textbf{60.42} & \textbf{95.18} & \textbf{86.96} & 86.04 & 74.61 & \textbf{88.09} \\
\midrule
\multicolumn{11}{l}{\emph{VideoSAUR encoder}}\\
\midrule
SlotFormer & -- & 7.11 & 88.35 & 86.23 & 63.17 & 95.96 & 89.00 & 93.13 & 87.10 & 92.61 \\
OCVP-Seq & -- & 6.59 & 88.67 & 87.33 & 65.32 & 96.51 & 90.54 & \textbf{93.24} & 87.21 & 92.43 \\
OC-JEPA & 0 & 3.17 & 84.87 & 80.96 & 51.25 & 93.70 & 83.00 & 90.58 & 82.68 & 91.00 \\
C-JEPA (full data) & 4 & 3.21 & 88.10 & 86.44 & 63.74 & 95.94 & 89.13 & 91.94 & 85.14 & 92.27 \\
In-JEPA (full data) & -- & 5.54 & 89.77 & 88.94 & 69.79 & 96.97 & 91.66 & 93.15 & 87.20 & 93.03 \\
C-JEPA (random 2\%) & 4 & \textbf{0.08} & 87.03 & 85.06 & 60.43 & 95.75 & 88.45 & 89.11 & 80.56 & 91.74 \\
In-JEPA (random 2\%) & -- & 0.12 & 87.95 & 86.33 & 63.57 & 96.15 & 89.66 & 90.37 & 82.64 & 92.18 \\
C-JEPA (event 2\%) & 4 & \textbf{0.08} & 85.83 & 82.57 & 55.13 & 95.00 & 86.47 & 88.56 & 79.29 & 91.35 \\
In-JEPA & -- & 0.11 & \textbf{90.14} & \textbf{89.59} & \textbf{71.11} & \textbf{97.32} & \textbf{92.50} & \textbf{93.24} & \textbf{87.33} & \textbf{93.19} \\
\bottomrule
\end{tabular*}
\caption{CLEVRER validation accuracy and measured world-model training time over 30 epochs, excluding shared slot extraction. $\lvert\mathcal{M}\rvert$ is the number of objects masked by C-JEPA. Across tables, bold marks the best value for each metric \mbox{within its comparison group.}}
\label{tab:clevrer}
\end{table*}

\section{Experiments}

\noindent\textbf{Datasets and baselines.}
CLEVRER \citep{yi2020clevrer} evaluates descriptive, explanatory, predictive, and counterfactual reasoning. We compare with Object-Centric JEPA (OC-JEPA) and Causal-JEPA (C-JEPA) \citep{nam2026cjepa}, SlotFormer \citep{wu2023slotformer}, and sequential Object-Centric Video Prediction (OCVP-Seq) \citep{villar2023ocvp}. Push-T is a planar manipulation benchmark \citep{chi2025diffusionpolicy}; we follow DINO-WM's latent planning setup \citep{zhou2025dinowm}. MOVi-C \citep{greff2022kubric} tests recursive prediction under texture, camera motion, occlusion, and more objects.

\noindent\textbf{Evaluation.}
Within each CLEVRER encoder track, local comparisons use the same frozen slots, rollout procedure, ALOE architecture, training schedule, and evaluator \citep{ding2021aloe}. Matching our supplement, descriptive, explanatory, and counterfactual QA use observation-prefix slots, while predictive QA uses extended rollouts. Each world model trains a separate joint ALOE over all question types; during joint training, more accurate predictive rollouts update shared ALOE parameters, improving reasoning on the other three question types despite identical observation prefixes. The SAVi track uses the released checkpoint \citep{kipf2022savi}; separate VideoSAUR checkpoints are trained for CLEVRER, Push-T, and MOVi-C \citep{zadaianchuk2023videosaur} with a frozen DINOv2 backbone \citep{oquab2024dinov2} (Supplementary Figure~A1). Push-T trains on all expert demonstrations and evaluates 150 trajectories under a common CEM planner \citep{rubinstein1999cem}; OC-JEPA and C-JEPA are retrained, paired runs on identical warm-history manifests. MOVi-C evaluates both the 125-video holdout with frame-wise Hungarian matching \citep{kuhn1955hungarian} and all 999 official test videos in normalized latent and \mbox{decoded mask space.}

\noindent\textbf{Experimental protocol.}
Because CLEVRER's public test server is unavailable, we follow C-JEPA and report on all 5{,}000 official validation videos with final-epoch checkpoints \citep{yi2020clevrer,nam2026cjepa}. The six VideoSAUR C-JEPA and In-JEPA runs in Table~\ref{tab:clevrer} (full data, random 2\%, and interaction-aware 2\%), the CLEVRER prediction errors grouped by collision status, and the 999-video MOVi-C evaluation are averaged over three training seeds. Push-T aggregates three evaluation seeds. We report measured GPU-hours for 30 epochs of world-model training. Timing includes checkpoint writing and starts after shared slot extraction. Subsequent 400-epoch ALOE training takes 24.65~h for In-JEPA and 23.74~h for C-JEPA on one NVIDIA A800 GPU. The base predictor has 3.59M parameters, and the learned residual mixer adds 49{,}152.

\subsection{CLEVRER Reasoning}
\label{sec:efficiency}

Table~\ref{tab:clevrer} shows that \method{} achieves the highest overall accuracy with either frozen encoder and leads C-JEPA on all three matched VideoSAUR training regimes. With VideoSAUR, \method{} on the 2\% interaction-aware subset reaches 90.14\% overall and 71.11\% counterfactual accuracy in 0.11~GPU-h, close to its full-data scores of 89.77\% and 69.79\%. In-JEPA leads matched C-JEPA by 4.31 percentage points in overall accuracy and 15.98 points on counterfactual questions. The corresponding gains are 0.92 and 3.14 points on the random 2\% subset, and 1.67 and 6.05 points on full data (Supplementary Table~A4). At the same 2\% \mbox{training budget,} interaction-aware sampling raises overall accuracy from 87.95\% to 90.14\% for In-JEPA. C-JEPA reaches 85.83\% on those same interaction windows and 87.03\% on random windows. The paired comparison shows that the benefit of sampling around interactions depends on how the predictor learns from them. The gains on random and full-data regimes demonstrate that the inductive bias extends beyond \mbox{interaction-aware sampling.}

With SAVi, \method{} reaches 83.96\% overall and 60.42\% counterfactual accuracy in 0.14~GPU-h, slightly above its full-data variant. The full split contains 97 windows per training video. Each window comprises six observed states and ten targets at a stride of two frames. Across both encoders, \method{} uses 19{,}058 of 970{,}000 world-model training samples (1.96\%) and 2{,}220 optimizer updates (1.95\%), reducing VideoSAUR and SAVi world-model training time to 1.97\% and 2.39\% of full-data time, respectively, using unrounded times (Supplementary Table~A3).

Supplementary Table~A2 reports the VideoSAUR CLEVRER sweep over maximum token budget $K$. Each setting uses the same training subset and trains a separate ALOE reader with the same architecture, schedule, and evaluator. We use $K{=}4$ for the remaining CLEVRER and MOVi-C experiments that vary the number of residual tokens. Increasing $K$ from 4 to 7 lowers overall and predictive accuracy by 0.44 and 2.11 points, respectively, suggesting that a moderate token budget may limit shortcut learning. Increasing $K$ from 0 to 4 improves overall, counterfactual, and predictive accuracy by 0.37, 1.56, and 1.04 points, respectively. Keeping residual tokens at inference changes overall and predictive accuracy by 0.01 and 0.03 points, consistent with the gains coming from their use during training.

\begin{table*}[t]
\centering
\renewcommand{\arraystretch}{1.06}
\setlength{\tabcolsep}{0.7pt}
\begin{tabular*}{\textwidth}{@{\extracolsep{\fill}}lllcccccccc@{}}
\toprule
\multirow{2}{*}[-0.55ex]{Training data}
& \multirow{2}{*}[-0.55ex]{%
    \begin{tabular}[c]{@{}c@{}}
    Injection\\
    method
    \end{tabular}}
& \multirow{2}{*}[-0.55ex]{%
    \begin{tabular}[c]{@{}c@{}}
    Residual\\
    mixer
    \end{tabular}}
& \multirow{2}{*}[-0.55ex]{%
    \begin{tabular}[c]{@{}c@{}}
    Average per\\
    que. (\%) $\uparrow$
    \end{tabular}}
& \multicolumn{2}{c}{Counterfactual (\%) $\uparrow$}
& \multicolumn{2}{c}{Explanatory (\%) $\uparrow$}
& \multicolumn{2}{c}{Predictive (\%) $\uparrow$}
& \multirow{2}{*}[-0.55ex]{%
    \begin{tabular}[c]{@{}c@{}}
    Descriptive\\
    (\%) $\uparrow$
    \end{tabular}} \\
\cmidrule(lr){5-6}
\cmidrule(lr){7-8}
\cmidrule(lr){9-10}
& & & & per opt. & per que. & per opt. & per que. & per opt. & per que. & \\
\midrule
\multirow{6}{*}{\shortstack[l]{Full data}}
& \multirow{3}{*}{\shortstack[l]{State\\replacement}}
& None & 89.75 & 89.28 & 70.64 & 97.04 & 91.82 & 91.22 & 83.72 & 93.07 \\
& & Parameter-free & 89.80 & 88.85 & 69.51 & 97.05 & 91.91 & 93.63 & \textbf{88.25} & 93.02 \\
& & Learned & 89.82 & 89.24 & 70.15 & 97.03 & 91.85 & 93.47 & 87.92 & 92.97 \\
& \multirow{3}{*}{\shortstack[l]{Token\\concatenation}}
& None & 88.81 & 87.62 & 66.35 & 96.30 & 89.85 & 90.14 & 81.75 & 92.92 \\
& & Parameter-free & 90.19 & 89.43 & 71.02 & 97.13 & 92.25 & 93.64 & 88.23 & 93.25 \\
& & Learned & \textbf{90.36} & \textbf{89.81} & \textbf{71.91} & \textbf{97.36} & \textbf{92.77} & \textbf{93.66} & 88.09 & \textbf{93.27} \\
\midrule
\multirow{6}{*}{%
    \shortstack[l]{%
    $\sim$2\% data\\
    (latent-change)}}
& \multirow{3}{*}{\shortstack[l]{State\\replacement}}
& None & 89.61 & 88.84 & 69.20 & 96.88 & 91.35 & 91.28 & 83.69 & \textbf{93.19} \\
& & Parameter-free & 89.55 & 88.61 & 68.43 & 96.86 & 91.46 & \textbf{92.37} & \textbf{85.97} & 93.07 \\
& & Learned & 86.86 & 83.52 & 57.58 & 94.85 & 86.02 & 90.46 & 82.62 & 92.23 \\
& \multirow{3}{*}{\shortstack[l]{Token\\concatenation}}
& None & 89.87 & 89.22 & 70.44 & 97.16 & 92.34 & 91.31 & 83.86 & 93.18 \\
& & Parameter-free & \textbf{90.03} & \textbf{89.50} & \textbf{70.94} & \textbf{97.25} & \textbf{92.39} & 92.25 & 85.56 & 93.19 \\
& & Learned & 88.70 & 87.11 & 65.10 & 96.05 & 89.42 & 91.45 & 84.20 & 92.88 \\
\midrule
\multirow{6}{*}{%
    \shortstack[l]{%
    $\sim$2\% data\\
    (interaction-\\aware)}}
& \multirow{3}{*}{\shortstack[l]{State\\replacement}}
& None & 89.13 & 88.81 & 69.33 & 96.80 & 91.27 & 89.97 & 81.65 & 92.64 \\
& & Parameter-free & 87.53 & 83.95 & 58.22 & 95.31 & 87.08 & 90.54 & 82.81 & 92.88 \\
& & Learned & 89.57 & 88.23 & 67.55 & 96.81 & 91.22 & 92.15 & 85.59 & \textbf{93.31} \\
& \multirow{3}{*}{\shortstack[l]{Token\\concatenation}}
& None & 89.75 & 89.25 & 70.36 & 97.17 & 92.47 & 91.23 & 83.55 & 93.02 \\
& & Parameter-free & 89.58 & 88.98 & 69.61 & 96.97 & 91.64 & 92.49 & 86.06 & 92.88 \\
& & Learned & \textbf{90.14} & \textbf{89.54} & \textbf{71.12} & \textbf{97.37} & \textbf{92.72} & \textbf{93.44} & \textbf{87.60} & \textbf{93.13} \\
\bottomrule
\end{tabular*}
\caption{In-JEPA ablations on CLEVRER with VideoSAUR.}
\label{tab:ablation}
\end{table*}

\subsection{Ablation Study}

Table~\ref{tab:ablation} separates residual use, relational exchange, and data sampling in single-seed experiments. State replacement substitutes the residual cue for the last observed slot. Token concatenation appends the cue to the intact history. Preserving the final observed state via token concatenation outperforms state replacement across the full-data learned-mixer setting (90.36\% and 71.91\% versus 89.82\% and 70.15\% overall and counterfactual accuracy), because the predictor retains both static scene configuration and motion departure cues. Cross-object exchange provides the primary relational gain: under full-data token concatenation, counterfactual accuracy rises from 66.35\% without a mixer to 71.02\% with parameter-free exchange and 71.91\% with learned projections. Under the 2\% subsets, interaction-aware sampling with the learned mixer reaches 90.14\% overall and 71.12\% counterfactual accuracy, while metadata-free latent-change sampling with parameter-free exchange still attains 90.03\% and 70.94\%.

\subsection{Push-T Planning}

\begin{table}[t]
\centering
\renewcommand{\arraystretch}{1.10}
\setlength{\tabcolsep}{1.4pt}
\begin{tabular*}{\columnwidth}{@{\extracolsep{\fill}}lcccc@{}}
\toprule
Model
& \shortstack[c]{Tokens\\per frame}
& Dimension
& $\lvert\mathcal{M}\rvert$
& \begin{tabular}[c]{@{}c@{}}Success\\rate (\%) $\uparrow$\end{tabular} \\
\midrule
DINO-WM-Reg. & 196 & 384 & N/A & \textbf{90.00} \\
JEPA-WM      & 256 & 384 & N/A & 43.33 \\
LeWM         & 1   & 192 & N/A & 41.33 \\
\midrule
OC-DINO-WM & 6 & 128 & N/A & 58.00 \\
OC-JEPA    & 6 & 128 & 0   & 74.00 \\
C-JEPA     & 6 & 128 & 1   & 87.33 \\
C-JEPA     & 6 & 128 & 2   & 85.33 \\
In-JEPA    & 6 & 128 & 0   & \underline{89.33} \\
\bottomrule
\end{tabular*}
\caption{Push-T planning success over 150 trajectories. \mbox{Underlining marks} the best object-centric result.}
\label{tab:pusht}
\end{table}

Table~\ref{tab:pusht} reports local Push-T reproductions using paired warm-history manifests and a common CEM planner \citep{terver2026jepawm,maes2026leworldmodel,zhou2025dinowm,darcet2024registers,nam2026cjepa}. \method{} succeeds on 134 of 150 trajectories (89.33\%), leading the object-centric baselines and approaching DINO-WM-Reg.'s 90.00\% success rate. Its six 128-dimensional tokens per frame comprise four visual slots, one proprioceptive token, and one action token. DINO-WM-Reg. uses 196 tokens of dimension 384. On forecasts conditioned on expert actions, using shared state normalization, transition MSE ($\times 100$) is 4.83 for In-JEPA, 7.60 for JEPA-WM, and 17.00 for LeWM.

\subsection{Long-Horizon Prediction on MOVi-C}

\begin{figure}[t]
\centering
\includegraphics[width=\columnwidth]{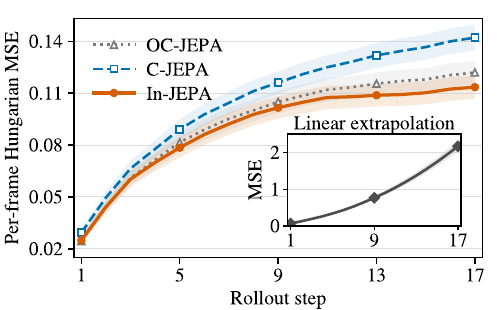}
\caption{Seventeen-step prediction on 125 held-out \mbox{MOVi-C} validation videos using seven observed frames. Shading denotes 95\% video-bootstrap intervals.}
\label{fig:movic}
\end{figure}

MOVi-C evaluates recursive prediction in scenes with textured backgrounds, camera motion, and occlusion. In-JEPA, C-JEPA, and OC-JEPA use 11 slots and share the full training split, update budget, and rollout evaluator. This setting tests the residual mechanism without interaction-aware sampling. On the 125-video validation holdout in Figure~\ref{fig:movic}, \method{} reaches a final-step latent MSE of 0.11346, a reduction of 20.15\% relative to C-JEPA (0.14209) and 6.97\% relative to OC-JEPA (0.12196). Since the slot order can change across frames, Hungarian matching pairs the predicted and target slots separately at each step before computing MSE. Averaged over all 17 steps, In-JEPA reduces MSE by 15.05\% relative to C-JEPA and 4.29\% relative to OC-JEPA. The advantage is larger later in the rollout. Relative to OC-JEPA, In-JEPA reduces mean MSE by 0.75\% over steps 1--4 and by 5.42\% over steps 9--17. Relative to C-JEPA, the corresponding reductions are 10.64\% and 16.96\%. Direct linear extrapolation reaches an MSE of 2.17 at step 17 (inset). In-JEPA uses deviations from linear continuation to train a predictor that can model nonlinear transitions.

Across all 999 official MOVi-C test videos, \method{} lowers normalized foreground latent error ($\times 100$) from 29.28 to 28.99 and raises decoded foreground mean intersection over union (mIoU) from 15.58\% to 16.81\% compared with OCVP-Seq. Supplementary Table~A7 reports the full three-seed results. The latent error is one minus the mean per-channel Pearson correlation between matched predicted and target foreground slots. Foreground mIoU compares predicted masks with ground-truth masks after decoding the predicted slots with the same frozen VideoSAUR decoder.

\section{Discussion and Future Work}

\noindent\textbf{Linearity of Latent Trajectories.}
On CLEVRER, mean linear-fit $R^2$ is 0.73 for near-constant-motion validation windows and 0.59 for event-selected training windows. Across 6{,}052 validation object windows with object-to-slot matches, the mean root-mean-square residual before normalization is 36.25\% higher when the tracked object participates in an observed collision (95\% video-bootstrap CI: 29.41--43.54\%). The corresponding six-frame $R^2$ values are close (0.656 and 0.665). In-JEPA reduces future-slot MSE relative to C-JEPA by 9.68$\pm$0.24\% on validation windows with an annotated collision in the observed or forecast frames (57.48\% of windows), and by 9.35$\pm$0.22\% on collision-free windows. In-JEPA turns departures from linear continuation into a learning signal, improving forecasts in \mbox{both collision and collision-free windows.}

\noindent\textbf{Residual Conditioning.}
CLEVRER and MOVi-C predict from slot history alone ($k{=}0$) at inference. On CLEVRER, predictive QA is 72.36$\pm$10.82\% with history alone, 72.38$\pm$10.90\% with residual tokens retained, and 72.33$\pm$10.92\% with first-difference features. The near-identical results support the role of residual conditioning as a training-time inductive bias for predicting state transitions. History-only inference keeps those gains while bypassing computation of residual tokens. In paired Push-T runs, retaining the four history-derived tokens at inference raises planning success \mbox{from 86.67\% to 90.67\%}.

\noindent\textbf{Scalability.}
The attention-based residual mixer accounts for 0.08\% of predictor FLOPs (0.71M of 890.38M). \mbox{Pairwise attention} scales quadratically with \mbox{token count}. Table~\ref{tab:scalability} reports timings on synthetic inputs that match each dataset's token configuration. DINO-WM uses 256 patch tokens per frame. In-JEPA takes 0.73--0.75~ms per forecast block. On CLEVRER, it predicts all ten future frames jointly in 0.74~ms, while DINO-WM takes 120.12~ms autoregressively for the same horizon, a 162-fold difference. The benchmark times only the predictor, with both encoders and residual-token computation outside the measurement. We plan to retrain the slot extractor on denser scenes with more objects and use FlashAttention for larger slot counts. Learned interaction detectors and nonlinear continuations are additional directions for extending the framework to metadata-free sampling and curved or articulated motion.

\begin{table}[t]
\centering
\renewcommand{\arraystretch}{1.08}
\setlength{\tabcolsep}{2.2pt}
\begin{tabular*}{\columnwidth}{@{\extracolsep{\fill}}lclrr@{}}
\toprule
Dataset &
\begin{tabular}[c]{@{}c@{}}In-JEPA\\slots\end{tabular} &
Model &
\begin{tabular}[c]{@{}r@{}}Training\\(ms) $\downarrow$\end{tabular} &
\begin{tabular}[c]{@{}r@{}}Inference\\(ms) $\downarrow$\end{tabular} \\
\midrule
\multirow{2}{*}{Push-T} & \multirow{2}{*}{4} & In-JEPA & \textbf{6.88} & \textbf{0.75} \\
 & & DINO-WM & 13.62 & 3.16 \\
\midrule
\multirow{2}{*}{CLEVRER} & \multirow{2}{*}{7} & In-JEPA & \textbf{5.21} & \textbf{0.74} \\
 & & DINO-WM & 346.21 & 120.12 \\
\midrule
\multirow{2}{*}{MOVi-C} & \multirow{2}{*}{11} & In-JEPA & \textbf{5.95} & \textbf{0.73} \\
 & & DINO-WM & 46.59 & 15.54 \\
\bottomrule
\end{tabular*}
\caption{Predictor runtime on synthetic inputs (NVIDIA RTX PRO 5000, batch size 1, FP32). Training is timed per optimizer step and inference per forecast block (one frame for Push-T, ten for CLEVRER, and one for MOVi-C).}
\label{tab:scalability}
\end{table}

\section{Conclusion}

In-JEPA combines an inertial residual with interaction-aware training under a single future-state objective. On CLEVRER, it reaches 90.14\% overall accuracy using 1.96\% of world-model training samples and consistently surpasses C-JEPA across event-selected, random, and full-data regimes, while retaining strong accuracy under metadata-free latent-change sampling. With six compact input tokens, it succeeds on 134 of 150 Push-T trajectories, and on MOVi-C it lowers final-step latent MSE by 20.15\% versus C-JEPA while improving scale-independent latent error and decoded foreground mIoU over OCVP-Seq across all 999 test videos. Inertial residuals offer object-centric models a lightweight physical prior for predicting motion in scenes with and even without collisions.

\section*{Acknowledgments}
This work is in part supported by the National Natural Science Foundation of China (No. 42671596).

\bibliography{refs}

\clearpage
\input{technical-supplement}

\end{document}

%% file: technical-supplement.tex
\appendix
\setcounter{table}{0}
\renewcommand{\thetable}{A\arabic{table}}
\setcounter{figure}{0}
\renewcommand{\thefigure}{A\arabic{figure}}

\section{Supplementary Material}

\subsection{Notation}

Table~\ref{tab:notation} defines the symbols used throughout the \mbox{paper and supplement}.

\noindent\textbf{Token concatenation.}
Residual tokens are appended to the observed slots and their outputs are discarded. The selected model appends residual tokens after the learned mixer.

\noindent\textbf{State replacement.}
The cue substitutes for the final observed embedding of each selected slot. This alternative is evaluated only as an ablation.

\noindent\textbf{Mixer choices.}
The no-mixer variant passes normalized residuals directly. The parameter-free variant applies scaled self-attention with $Q{=}K{=}V{=}u^{1:N}$ and no learned projection; the final-history temporal embedding is added afterward. The learned variant uses bias-free query, key, and value projections. All rows use the same ALOE architecture, training schedule, and evaluator.

\subsection{Datasets}

\noindent\textbf{CLEVRER.}
CLEVRER contains rendered videos of moving and interacting objects together with descriptive, explanatory, predictive, and counterfactual questions. Each video has 128 RGB frames at $480{\times}320$ resolution and at most six visible objects. The official split contains 10{,}000 training, 5{,}000 validation, and 5{,}000 test videos. Because the public test server is unavailable, world models train on the training split, while method selection and local question-answering results use the official validation split. Descriptive questions have one answer; the other three types contain multiple options and are reported per option and per question. The frozen training slots have shape $128{\times}7{\times}128$. A world-model sample selects 16 states at raw-frame stride 2: six observed states and ten targets. There are 97 starts per training video, giving 970{,}000 training samples; the corresponding \mbox{validation universe has 485{,}000}.

\noindent\textbf{Push-T.}
Push-T is a planar manipulation task in which a circular blue pusher moves a green T-shaped block toward a gray goal pose. RGB observations are $224{\times}224$; the proprioceptive state and action have dimensions four and two. The released predictor split reports 18{,}410 training trajectories and 21 validation trajectories. The frozen encoder is trained separately on randomized-motion renders, while the predictor and planner consume all expert trajectories. We retain four visual slots and append proprioception and action. Each result aggregates 150 trajectories across three evaluation seeds; the row-level provenance is detailed below.

\noindent\textbf{MOVi-C.}
MOVi-C contains photorealistic multi-object videos with textured objects, camera motion, occlusion, and a composited natural background. We use the official v1 split: 9{,}737 training, 250 validation, and 999 test videos, each 24 frames long. Decoded validation RGB has shape $24{\times}128{\times}128{\times}3$. The frame encoder receives images resized to $224{\times}224$, and the frozen slot encoder produces $24{\times}11{\times}128$ states. Encoder metrics use all 250 validation videos. Main-paper Figure~3 uses the fixed 125-video \texttt{history\_holdout} partition of the official validation split, with identical video IDs for all world models, while Table~\ref{tab:movic-999} evaluates three training seeds across all 999 \mbox{official test videos}.

\begin{table*}[t]
\centering
\small
\setlength{\tabcolsep}{5pt}
\begin{tabular*}{\textwidth}{@{\extracolsep{\fill}}lm{0.78\textwidth}@{}}
\toprule
Notation & Description \\
\midrule
$x_t$ & RGB observation at video time $t$. \\
$E$ & Frozen object-centric encoder used before world-model training. \\
$z_t^i\in\mathbb{R}^{d}$ & Latent state of slot $i$ at time $t$; $z_t=(z_t^1,\ldots,z_t^N)$. \\
$N,d$ & Number and dimension of slots. All encoders use $d{=}128$; $N$ is 7, 4, and 11 for \mbox{CLEVRER, Push-T, and MOVi-C}. \\
$H,T$ & Numbers of observed and predicted latent steps. The main CLEVRER setting uses $H{=}6$ and $T{=}10$. \\
$f_\theta$ & Slot predictor, trained against future states produced by the frozen encoder. \\
$\hat b^i,\hat v^i$ & Ordinary least-squares intercept and latent trend for slot $i$. \\
$\tilde z_{H-1}^i$ & Constant-velocity least-squares extrapolation at the final observed step. \\
$r^i$ & Inertial residual $z_{H-1}^i-\tilde z_{H-1}^i$. \\
$\bar r^i,u^i$ & Robustly normalized residual and its stabilized unit-normalized form; both use $\epsilon{=}10^{-6}$. \\
$M_\psi$ & Learned residual mixer with 49{,}152 trainable parameters. \\
$a^i$ & Mixed residual token for slot $i$, including the final-history temporal embedding. \\
$K,k$ & Maximum residual-token budget and per-sample token count; $k$ is sampled from zero through $K$, with $K{=}4$ in the selected model. \\
$\mathcal D,\mathcal D_I$ & Full CLEVRER world-model set (970{,}000 training samples) and its subset selected by interaction-aware sampling (19{,}058 training samples). \\
$\lvert\mathcal M\rvert$ & Number of object histories masked by C-JEPA. \\
\bottomrule
\end{tabular*}
\caption{Notation used throughout the paper and supplement.}
\label{tab:notation}
\end{table*}

\begin{table}[t]
\centering
\small
\renewcommand{\arraystretch}{1.08}
\setlength{\tabcolsep}{2.4pt}
\begin{tabular*}{\columnwidth}{@{\extracolsep{\fill}}ccrrr@{}}
\toprule
Model &
$K$ &
\multicolumn{1}{c}{\begin{tabular}[c]{@{}c@{}}Average per\\que. (\%) $\uparrow$\end{tabular}} &
\multicolumn{1}{c}{\begin{tabular}[c]{@{}c@{}}Counterfactual\\(\%) $\uparrow$\end{tabular}} &
\multicolumn{1}{c}{\begin{tabular}[c]{@{}c@{}}Predictive\\(\%) $\uparrow$\end{tabular}} \\
\midrule
\multirow{8}{*}{In-JEPA}
 & 0 & 89.77 & 69.56 & 86.56 \\
 & 1 & 89.17 & 68.71 & 83.86 \\
 & 2 & 89.91 & 70.80 & 85.44 \\
 & 3 & 89.30 & 68.84 & 84.62 \\
 & 4 & \textbf{90.14} & \textbf{71.12} & \textbf{87.60} \\
 & 5 & 89.34 & 67.76 & 84.82 \\
 & 6 & 89.90 & 69.86 & 84.96 \\
 & 7 & 89.70 & 69.10 & 85.49 \\
\bottomrule
\end{tabular*}
\caption{CLEVRER accuracy (\%) by residual-token budget $K$ (single seed). Across tables, bold marks the best value for each metric within its comparison group.}
\label{tab:full-k}
\end{table}

\subsection{Residual-Token Budget}

Table~\ref{tab:full-k} sweeps the maximum residual-token budget $K$ on VideoSAUR CLEVRER. Increasing $K$ from 0 to 4 improves overall, counterfactual, and predictive accuracy by 0.37, 1.56, and 1.04 percentage points, respectively. Increasing $K$ from 4 to 7 lowers overall and predictive accuracy by 0.44 and 2.11 points, respectively, suggesting that a moderate token budget may limit shortcut learning. Keeping residual tokens at inference changes overall and predictive accuracy by 0.01 and 0.03 points, consistent with the gains coming from their \mbox{use during training}.

\subsection{Frozen Object-Centric Encoders}

\begin{figure*}[t]
\centering
\includegraphics[width=\textwidth]{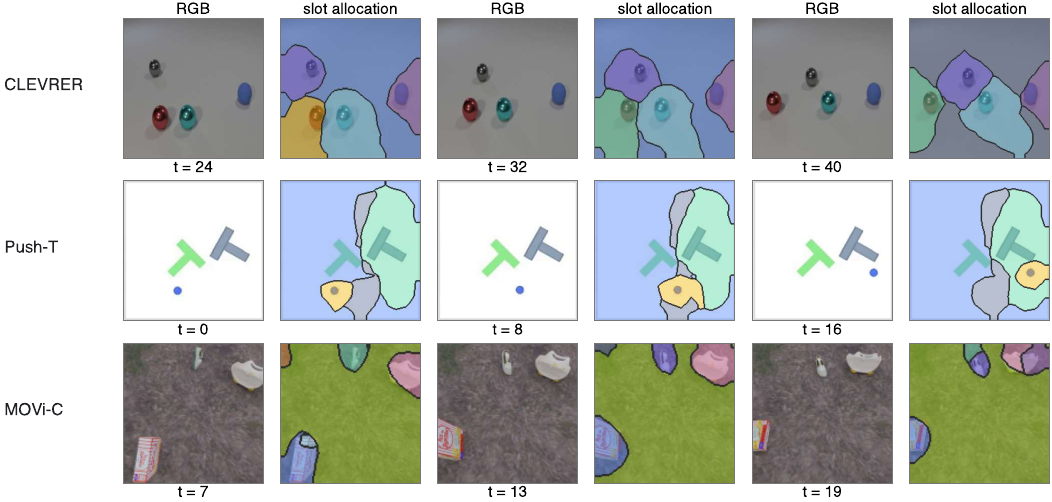}
\caption{VideoSAUR slot assignments on CLEVRER, Push-T, and MOVi-C. Colors identify the same slot across frames.}
\label{fig:slot_visualizations}
\end{figure*}

\noindent\textbf{Common VideoSAUR design.}
All headline tracks use VideoSAUR with a frozen DINOv2-S/14 frame backbone. Patch tokens from the last DINO block and its key features have dimension 384. A two-layer MLP with layer normalization projects them to 128 dimensions; two Slot Attention iterations form the object slots. A three-iteration first-step corrector initializes temporal tracking. The SlotMixer decoder allocates patches to slots, and the resulting 128-dimensional slot states are frozen before any world-model training. Following the RGB/allocation-pair convention used to inspect object-centric encoders, Figure~\ref{fig:slot_visualizations} overlays every hard decoder assignment while keeping slot colors temporally consistent. This exposes object--slot correspondence without implying that a feature-allocation territory is itself a semantic object mask; all predictors consume the slot vectors rather than the displayed overlays.

\noindent\textbf{CLEVRER encoder.}
Frames are resized to $196{\times}196$, yielding 196 DINO patches. We use seven slots, a three-block/four-head decoder allocator, and a one-block/four-head temporal predictor. Encoder training samples one six-frame clip per video at frame stride 2; validation uses ten-frame clips at the same stride. Training applies a horizontal flip with probability 0.5. The loss combines DINO feature reconstruction at weight 1 with temporal feature-similarity prediction at weight 0.3 and temperature 0.15. VideoSAUR is optimized for 100{,}000 steps with Adam, batch size 32, effective learning rate $10^{-4}$, 2{,}000 warmup steps, exponential decay, and gradient clipping at 0.05. Figure~\ref{fig:slot_visualizations} and slot extraction use the checkpoint with SHA-256 prefix \texttt{6eea3d9054f2}.

\noindent\textbf{Push-T encoder.}
The Push-T encoder keeps four slots and the same $196$-patch, 128-dimensional architecture. Training and validation use six-frame clips at stride 2; training applies the same 0.5 horizontal-flip probability. The feature-reconstruction loss has weight 1, and the temporal-similarity term has weight 0.25 and temperature 0.25. The 100{,}000-step Adam run uses batch size 64, an effective learning rate of $2{\times}10^{-4}$ after batch-size scaling, 2{,}000 warmup steps, exponential decay, and gradient clipping at 0.05. The frozen checkpoint has SHA-256 prefix \texttt{25c11c8359e8}. The encoder produces only the four visual slots; action and proprioceptive tokens are introduced by the \mbox{downstream world model}.

\noindent\textbf{MOVi-C encoder.}
For MOVi-C, frozen DINOv2-S/14 features are cached once at $224{\times}224$: each frame supplies 256 patch tokens of dimension 384, stored in half precision. VideoSAUR uses 11 slots, a two-block/four-head decoder allocator, and no feature-reconstruction term; its temporal-similarity loss has weight 0.1 and temperature 0.075. Training samples a random four-frame chunk from each 24-frame video, while validation processes all 24 frames. The encoder is trained for 100{,}000 Adam steps with batch size 64, effective learning rate $2{\times}10^{-4}$, 2{,}500 warmup steps, exponential decay, and gradient clipping at 0.05. Its final validation loss is 0.54; foreground video adjusted Rand index (ARI), image ARI, video mean best overlap (mBO), and image mBO are 0.40, 0.61, 0.18, and 0.26. The final checkpoint has SHA-256 prefix \texttt{595a0e3edafd}. These measures describe the frozen encoder and are separate from the latent rollout error in main-paper Figure~3.

\noindent\textbf{Visualization reproducibility.}
Figure~\ref{fig:slot_visualizations} shows CLEVRER video 10800 (frames 24, 32, 40), Push-T trajectory 0 (frames 0, 8, 16), and MOVi-C video 000090 (frames 7, 13, 19). Reloading each checkpoint reproduced identical slots and allocations for all three rows. The paper package retains the displayed frames, allocations, and source records.

\subsection{Implementation Details}

\noindent\textbf{CLEVRER predictor.}
The CLEVRER residual uses $H{=}6$: ordinary least squares is fit to $z_0^i,\ldots,z_4^i$ and evaluated at the final observed step. For equally spaced steps, this gives $\tilde z_5^i=-0.4z_0^i-0.1z_1^i+0.2z_2^i+0.5z_3^i+0.8z_4^i$. These coefficients are fixed rather than learned or tuned. The base predictor has six full-attention transformer blocks, 16 heads with effective width 8 for 128-dimensional tokens, a 2{,}048-dimensional feed-forward layer, and dropout 0.1. We verified these effective dimensions from the instantiated modules for every timed row. All CLEVRER rows use batch size 256, 30 epochs, 32-bit floating-point arithmetic, AdamW at $5{\times}10^{-4}$ without a scheduler, and the final-epoch checkpoint. The full-data run executes 113{,}670 optimizer steps; a 19{,}058-sample run executes 2{,}220. The learned mixer adds 49{,}152 parameters to the 3{,}592{,}064-parameter base predictor. Training minimizes future-slot mean squared error only; validation and rollout remove the residual-token path ($k{=}0$).

\noindent\textbf{ALOE.}
ALOE receives 25 slot frames sampled at stride 5. Predictive questions shift the sampling window into the 160-frame rollout; descriptive, explanatory, and counterfactual questions use observed-prefix slots. Slots are projected from 128 to 16 dimensions and combined with question and answer tokens. The transformer has 12 layers, eight heads, a 512-dimensional feed-forward layer, maximum question and answer lengths 20 and 12, and a maximum of six objects plus one background slot. We train ALOE for 400 epochs with 16-bit floating-point arithmetic (FP16), batch sizes 512/1{,}024 for training/validation, Adam at $10^{-3}$, cosine decay, and 10\% warmup. Each predictor rollout trains a separate joint ALOE model over all question types; during joint training, more accurate predictive rollouts update shared ALOE parameters, improving reasoning on the other three question types despite identical observation prefixes. Subsequent 400-epoch ALOE training takes 24.65~h for In-JEPA and 23.74~h for C-JEPA on one NVIDIA A800 GPU.

\noindent\textbf{Push-T planning.}
The In-JEPA predictor uses $H{=}3$, $T{=}1$, and frame stride 5 on all expert trajectories. During training, all four visual residual tokens are concatenated after the learned mixer; this Push-T variant uses no random token selector or interaction-aware sampler. The evaluated checkpoint is the final checkpoint from the 30-epoch local run. At planning time, preserving the four history-derived residual tokens aids action selection (90.67\% versus 86.67\% without them on paired reruns). At every decision, CEM optimizes a five-step action horizon using 300 candidates, 30 elites, and 30 iterations; the selected block is executed before replanning. Each episode has a 50-step budget, and its target observation is offset 25 steps from the initial state.

\noindent\textbf{MOVi-C predictor.}
The reported In-JEPA model uses $H{=}7$, $T{=}1$, frame stride 1, all 9{,}737 training videos, a learned mixer, and $k$ sampled uniformly from zero through four. Training runs for 20{,}520 matched optimizer updates with AdamW at $5{\times}10^{-4}$ and uses the final-update checkpoint. OC-JEPA and C-JEPA use the same training videos, update count, and rollout evaluator.

\subsection{World-Model Training Time}

\begin{table*}[t]
\centering
\small
\setlength{\tabcolsep}{2.2pt}
\begin{tabular*}{\textwidth}{@{\extracolsep{\fill}}lllrrrrr@{}}
\toprule
Encoder & Model & Training data & \begin{tabular}[c]{@{}c@{}}Training\\samples\end{tabular} & Data (\%) & Updates & Updates (\%) & GPU-h $\downarrow$ \\
\midrule
VideoSAUR & In-JEPA & Full data          & 970{,}000 & 100.00 & 113{,}670 & 100.00 & 5.54 \\
VideoSAUR & C-JEPA  & Full data          & 970{,}000 & 100.00 & 113{,}670 & 100.00 & 3.21 \\
VideoSAUR & In-JEPA & Random 2\%         & 19{,}058  & 1.96   & 2{,}220   & 1.95   & 0.12 \\
VideoSAUR & C-JEPA  & Random 2\%         & 19{,}058  & 1.96   & 2{,}220   & 1.95   & \textbf{0.08} \\
VideoSAUR & C-JEPA  & Interaction-aware  & 19{,}058  & 1.96   & 2{,}220   & 1.95   & \textbf{0.08} \\
VideoSAUR & In-JEPA & Interaction-aware  & 19{,}058  & 1.96   & 2{,}220   & 1.95   & 0.11 \\
\midrule
SAVi      & In-JEPA & Full data          & 970{,}000 & 100.00 & 113{,}670 & 100.00 & 5.69 \\
SAVi      & In-JEPA & Interaction-aware  & 19{,}058  & 1.96   & 2{,}220   & 1.95   & \textbf{0.14} \\
\bottomrule
\end{tabular*}
\caption{Measured world-model training time over 30 epochs on CLEVRER, excluding shared slot extraction.}
\label{tab:compute}
\end{table*}

\begin{figure*}[t]
\centering
\includegraphics[width=\textwidth]{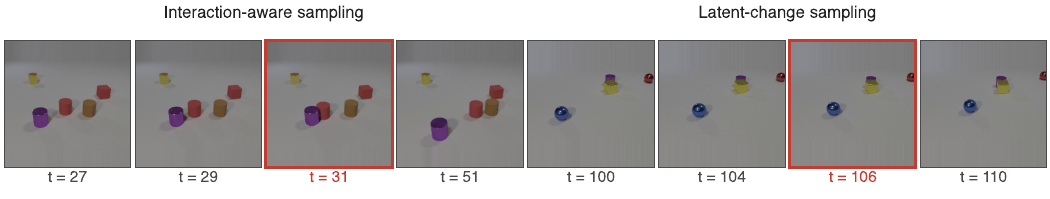}
\caption{CLEVRER examples of interaction-aware sampling (left) and latent-change sampling (right). \mbox{Red boxes mark the selected anchors.}}
\label{fig:sampling_visualizations}
\end{figure*}

Each interaction-aware run executes 30 epochs with 74 optimizer steps per epoch (2{,}220 total). VideoSAUR In-JEPA takes 0.11~GPU-h (6.55~min) and SAVi In-JEPA takes 0.14~GPU-h (8.14~min), using 1.96\% of the full-data samples and 1.95\% of its updates; their sampled-to-full timing ratios are 1.97\% and 2.39\%, respectively (Table~\ref{tab:compute}). The ratios are based on unrounded training times.

All rows use batch size 256, 32-bit floating-point arithmetic with automatic mixed precision and TensorFloat-32 disabled, and AdamW at $5{\times}10^{-4}$ with weight decay 0.01. They use no scheduler, per-epoch validation, or validation-based checkpoint selection; the final-epoch checkpoint is retained. Timing includes checkpoint writing and starts \mbox{after shared slot extraction}.

\subsection{Experimental Configurations}

\begin{table*}[t]
\centering
\small
\renewcommand{\arraystretch}{1.08}
\setlength{\tabcolsep}{1.2pt}
\begin{tabular*}{\textwidth}{@{\extracolsep{\fill}}lccccccccc@{}}
\toprule
\multirow{2}{*}[-0.55ex]{Model (VideoSAUR)}
& \multirow{2}{*}[-0.55ex]{\begin{tabular}[c]{@{}c@{}}GPU-h\\$\downarrow$\end{tabular}}
& \multirow{2}{*}[-0.55ex]{\begin{tabular}[c]{@{}c@{}}Average per\\que. (\%) $\uparrow$\end{tabular}}
& \multicolumn{2}{c}{Counterfactual (\%) $\uparrow$}
& \multicolumn{2}{c}{Explanatory (\%) $\uparrow$}
& \multicolumn{2}{c}{Predictive (\%) $\uparrow$}
& \multirow{2}{*}[-0.55ex]{\begin{tabular}[c]{@{}c@{}}Descriptive\\(\%) $\uparrow$\end{tabular}} \\
\cmidrule(lr){4-5}
\cmidrule(lr){6-7}
\cmidrule(lr){8-9}
& & & per opt. & per que. & per opt. & per que. & per opt. & per que. & \\
\midrule
In-JEPA (event 2\%) & 0.11 & \textbf{90.14$\pm$0.33} & \textbf{89.59$\pm$0.25} & \textbf{71.11$\pm$0.85} & \textbf{97.32$\pm$0.08} & \textbf{92.50$\pm$0.29} & \textbf{93.24$\pm$0.31} & \textbf{87.33$\pm$0.51} & \textbf{93.19$\pm$0.25} \\
C-JEPA (event 2\%) & \textbf{0.08} & 85.83$\pm$0.49 & 82.57$\pm$0.45 & 55.13$\pm$0.85 & 95.00$\pm$0.21 & 86.47$\pm$0.50 & 88.56$\pm$0.57 & 79.29$\pm$1.03 & 91.35$\pm$0.39 \\
In-JEPA (random 2\%) & 0.12 & 87.95$\pm$1.23 & 86.33$\pm$1.93 & 63.57$\pm$4.49 & 96.15$\pm$0.66 & 89.66$\pm$1.60 & 90.37$\pm$1.49 & 82.64$\pm$2.23 & 92.18$\pm$0.57 \\
C-JEPA (random 2\%) & \textbf{0.08} & 87.03$\pm$1.17 & 85.06$\pm$0.97 & 60.43$\pm$2.09 & 95.75$\pm$0.14 & 88.45$\pm$0.33 & 89.11$\pm$1.36 & 80.56$\pm$2.53 & 91.74$\pm$1.07 \\
In-JEPA (full data) & 5.54 & 89.77$\pm$1.36 & 88.94$\pm$1.92 & 69.79$\pm$4.95 & 96.97$\pm$0.92 & 91.66$\pm$2.46 & 93.15$\pm$1.13 & 87.20$\pm$1.80 & 93.03$\pm$0.55 \\
C-JEPA (full data) & 3.21 & 88.10$\pm$0.97 & 86.44$\pm$1.72 & 63.74$\pm$3.84 & 95.94$\pm$0.64 & 89.13$\pm$1.60 & 91.94$\pm$0.62 & 85.14$\pm$1.08 & 92.27$\pm$0.39 \\
\bottomrule
\end{tabular*}
\caption{CLEVRER validation accuracy for the six VideoSAUR configurations in main-paper Table~1. Accuracy is reported as mean $\pm$ standard deviation across three training seeds. GPU-hours are from Table~\ref{tab:compute}.}
\label{tab:cjepa-control}
\end{table*}

Table~\ref{tab:cjepa-control} details three-seed standard deviations for the six VideoSAUR configurations in main-paper Table~1, and Table~\ref{tab:dataset-configs} summarizes dataset-specific In-JEPA configurations.

\begin{table*}[t]
\centering
\small
\setlength{\tabcolsep}{4pt}
\begin{tabular*}{\textwidth}{@{\extracolsep{\fill}}llllll@{}}
\toprule
Dataset & Training samples & $H/T$ & Residual-token policy & Mixer & Schedule / updates \\
\midrule
CLEVRER & 19{,}058 interaction-aware & $6/10$ & $k\sim\mathcal U\{0,\ldots,4\}$ & Learned & 30 epochs; 2{,}220 updates \\
CLEVRER & 970{,}000 full & $6/10$ & $k\sim\mathcal U\{0,\ldots,4\}$ & Learned & 30 epochs; 113{,}670 updates \\
Push-T & All expert samples & $3/1$ & All four visual residuals & Learned & 30 epochs; 232{,}230 updates \\
MOVi-C & All samples from 9{,}737 videos & $7/1$ & $k\sim\mathcal U\{0,\ldots,4\}$ & Learned & 20{,}520 updates \\
\bottomrule
\end{tabular*}
\caption{In-JEPA training and rollout settings for each dataset.}
\label{tab:dataset-configs}
\end{table*}

\subsection{Data Sampling}

\noindent\textbf{Common universe.}
Figure~\ref{fig:sampling_visualizations} contrasts examples retained by the two sampling rules. The CLEVRER world-model universe has 10{,}000 videos and 97 valid anchors per video. Both rules return exactly 19{,}058 training samples, so their completed rows use the same sample and optimizer-step budgets.

\noindent\textbf{Interaction-aware sampling rule.}
For each annotated interaction, the event frame is the latest of the six observed states and the ten targets follow at stride 2. The rule rejects a sample when an object changes from outside to inside the camera view during the following 20 raw frames, which span its prediction targets. Of 22{,}678 interaction anchors, 3{,}493 fail this entry check and 127 fall outside the complete-sample universe. Thus, event and entry metadata determine curriculum membership but never enter the loss or predictor input.

\noindent\textbf{Latent-change rule.}
The second rule uses frozen slots, PCA-64 whitening, least-squares innovation, onset contrast, a top-two-slot sum, the shared entry filter, non-maximum suppression, and top-$19{,}058$ selection. At anchor $a$, its score is
\begin{equation}
s(a)=\sum_{i\in\mathrm{top2}}\mathrm{ReLU}\big(R_a^i-\mathrm{med}_{a'}R_{a'}^i\big),
\end{equation}
where $R_a^i$ is the normalized extrapolation innovation for slot $i$ and the median covers the three preceding anchors. The two sampling rules overlap in 447 training samples, with Jaccard similarity of 1.19\%. For held-out interaction events, the latent-change score has an area under the receiver operating characteristic curve of 50.50\% and therefore selects changes that differ from the metadata rule.

\noindent\textbf{Matched training budgets.}
Across three training seeds (Table~\ref{tab:cjepa-control}), In-JEPA leads C-JEPA by 4.31 points in overall accuracy and 15.98 points on counterfactual questions on the event 2\% subset. The corresponding gains are 0.92 and 3.14 points on the random 2\% subset, and 1.67 and 6.05 points on all 970{,}000 VideoSAUR samples. In-JEPA achieves its highest overall accuracy on the event 2\% subset, while C-JEPA scores 85.83\% on that subset and 87.03\% on \mbox{the random subset}.

\subsection{OLS Window Sensitivity}

\begin{table}[t]
\centering
\small
\begin{tabular}{lc}
\toprule
OLS fit window (frames) & Validation MSE $\downarrow$ \\
\midrule
2 & 0.02397 \\
3 & 0.02395 \\
4 & \textbf{0.02394} \\
5 & 0.02398 \\
\bottomrule
\end{tabular}
\caption{Sensitivity to the OLS fitting window on CLEVRER. All predictors use training seed 42 and six observed frames. We report future-slot MSE averaged over ten prediction steps and 485{,}000 validation windows, \mbox{with $k{=}0$ at inference}.}
\label{tab:ols-window}
\end{table}

Table~\ref{tab:ols-window} evaluates sensitivity to the OLS fitting window. Across two to five frames, validation MSE shifts by at most 0.17\% (0.02394 to 0.02398), \mbox{confirming window robustness}.

\subsection{Evaluation Details}

\noindent\textbf{Benchmark protocols.}
VideoSAUR and SAVi tracks are never pooled; each predictor trains a separate 400-epoch ALOE model with the same evaluator. On Push-T, every main-paper Table~3 entry is a local evaluation over 150 trajectories across three evaluation seeds on common warm-history manifests, CEM planner, and success criterion; OC-JEPA and C-JEPA are retrained, paired runs \mbox{on identical manifests}.

\noindent\textbf{Long-horizon prediction on MOVi-C.}
Main-paper Figure~3 reports 17-step predictions from seven observed frames on 125 held-out validation videos. The learned models feed predictions back recursively. Direct linear extrapolation fits an affine least-squares trend to each slot on frames 0--6 and evaluates it on frames 7--23. We report per-frame Hungarian-matched latent MSE and 95\% video-bootstrap intervals. At step 17, errors are 0.11346 for In-JEPA, 0.14209 for C-JEPA, and 0.12196 for OC-JEPA. Direct linear extrapolation reaches 2.17 (inset).

\begin{table}[t]
\centering
\small
\setlength{\tabcolsep}{3.0pt}
\begin{tabular*}{\columnwidth}{@{\extracolsep{\fill}}lcc@{}}
\toprule
Model &
\begin{tabular}[c]{@{}c@{}}Norm. FG Latent\\Error ($\times 100$) $\downarrow$\end{tabular} &
\begin{tabular}[c]{@{}c@{}}Decoded FG-mIoU\\(\%) $\uparrow$\end{tabular} \\
\midrule
OCVP-Seq & 29.28$\pm$0.06 & 15.58$\pm$0.11 \\
In-JEPA  & \textbf{28.99$\pm$0.22} & \textbf{16.81$\pm$0.63} \\
\bottomrule
\end{tabular*}
\caption{MOVi-C foreground prediction across all 999 official test videos and all 17 rollout steps. Values are mean $\pm$ standard deviation across three training seeds.}
\label{tab:movic-999}
\end{table}

\noindent\textbf{MOVi-C 999-video evaluation.}
Across all 999 official MOVi-C test videos (Table~\ref{tab:movic-999}), In-JEPA achieves a lower normalized foreground latent error than OCVP-Seq ($\times 100$: 28.99 versus 29.28) and a higher decoded foreground mIoU (16.81\% versus 15.58\%). The normalized error is one minus the mean per-channel Pearson correlation between matched predicted and target foreground slots, pooled across all videos and prediction steps. Foreground mIoU measures the overlap between predicted and ground-truth object masks, with predictions decoded by the same frozen VideoSAUR decoder. The two metrics capture complementary gains in latent prediction and foreground segmentation \mbox{on rendered multi-object scenes}.